\documentclass[conference]{IEEEtran}
\IEEEoverridecommandlockouts
\usepackage{cite}
\usepackage{amsmath,amssymb,amsfonts}
\usepackage{algorithmic}
\usepackage{graphicx}
\usepackage{textcomp}
\usepackage{xcolor}
\usepackage{booktabs}
\usepackage{multirow}
\usepackage{hyperref}
\usepackage{float}

\def\BibTeX{{\rm B\kern-.05em{\sc i\kern-.025em b}\kern-.08em
    T\kern-.1667em\lower.7ex\hbox{E}\kern-.125emX}}

\makeatletter
\newcommand{\linebreakand}{%
  \end{@IEEEauthorhalign}
  \hfill\mbox{}\par
  \mbox{}\hfill\begin{@IEEEauthorhalign}
}
\makeatother

\begin{document}

\title{Tag Entropy: A Structure-Agnostic Curriculum Learning Framework for Graph Neural Networks}

\author{
\IEEEauthorblockN{Dulara Madhusanka}
\IEEEauthorblockA{\textit{Sri Lanka Institute of} \\
\textit{Information Technology} \\
Malabe, Sri Lanka \\
it24101566@my.sliit.lk}
\and
\IEEEauthorblockN{Sanka Mohottala}
\IEEEauthorblockA{\textit{University of Sri} \\
\textit{Jayewardenepura} \\
Nugegoda, Sri Lanka \\
sanka@sjp.ac.lk}
\and
\IEEEauthorblockN{Asiri Gawesha Lindamulage}
\IEEEauthorblockA{\textit{Sri Lanka Institute of} \\
\textit{Information Technology} \\
Malabe, Sri Lanka \\
asiri.l@sliit.lk}

\linebreakand

\IEEEauthorblockN{Savini Kommalage}
\IEEEauthorblockA{\textit{Sri Lanka Institute of} \\
\textit{Information Technology} \\
Malabe, Sri Lanka \\
it24100641@my.sliit.lk}
\and
\IEEEauthorblockN{Mahima Weerasinghe}
\IEEEauthorblockA{\textit{Sri Lanka Institute of} \\
\textit{Information Technology} \\
Malabe, Sri Lanka \\
mahima.w@sliit.lk}
\and
\IEEEauthorblockN{Dharshana Kasthurirathna}
\IEEEauthorblockA{\textit{University of Colombo School of Computing} \\
Colombo, Sri Lanka \\
dka@ucsc.cmb.ac.lk}

\linebreakand

\IEEEauthorblockN{Charith Abhayaratne}
\IEEEauthorblockA{\textit{The University of Sheffield} \\
Sheffield, United Kingdom \\
c.abhayaratne@sheffield.ac.uk}
}

\maketitle

\begin{abstract}

Curriculum Learning (CL) orders training samples from easy to hard, but its application to graphs remains limited: existing methods rely on architecture-specific signals such as training loss, or on hand-crafted structural heuristics that do not transfer across datasets. Standard Graph Neural Network (GNN) training sidesteps this entirely, sampling at random and ignoring substantial informational variation across graphs. While pre-defined, generalizable difficulty scores are well established for text and images, no analogue exists for graphs. We propose Tag Entropy, a static, model-agnostic scoring function that measures graph difficulty as the normalized Shannon entropy of node attribute distributions. The same formulation applies to graphs with single discrete tags and to those with high-dimensional categorical features, with the latter handled through a lossless tuple-to-integer compression that preserves joint atom states. Combined with a root-pacing schedule that gradually introduces higher-entropy graphs, the framework requires no pretraining and no domain expertise. Across PROTEINS, MUTAG, NCI1, and OGBG-MOLHIV with GCN, GAT, and GIN backbones, Tag Entropy is competitive with or exceeds twelve baselines. The largest gains appear on architectures most sensitive to ordering: on PROTEINS, GIN improves from 74.11\% to 77.86\%, and on MUTAG, GAT improves from 69.47\% to 73.68\%.


\end{abstract}


\section{Introduction}
\label{sec:introduction}

Graph-structured data is ubiquitous across scientific and industrial domains, ranging from molecular property prediction and protein interaction analysis to social network classification and program reasoning \cite{gilmer2017neural,hu2020ogb}. Graph Neural Networks (GNNs) have emerged as the dominant paradigm for learning over such data, achieving strong results through message-passing architectures that aggregate neighborhood information into rich node and graph representations \cite{kipf2016gcn, velickovic2017gat, xu2018gin}.

GNN research spans three canonical tasks, namely node classification, where each vertex receives a label based on its features and local context, link prediction, where missing or future edges are inferred from observed structure, and graph classification, where an entire graph is assigned a single label representing a global property \cite{zhang2018link,hu2020ogb,morris2020tudataset}. Among these, graph classification is uniquely challenging, as the model must compress the variable-sized topology and feature distribution of a whole graph into a single representation, with real-world benchmarks spanning chemistry, human action recognition, and social networks~\cite{yan2018spatial,gu2021currmg} where graphs within a single dataset vary by orders of magnitude in size, density, and feature heterogeneity.

Curriculum Learning (CL) is a training paradigm that replaces the random sample ordering of standard neural network training with a structured progression from easy to hard examples, inspired by the observation that humans and animals acquire knowledge more effectively when concepts are introduced from simple to complex~\cite{bengio2009}. By presenting easier samples earlier in training and gradually exposing the model to harder ones, CL has been shown to improve convergence and generalization across vision, language, and graph domains~\cite{weinshall2018ttcl,platanios2019,zhou2023curbench}. The effectiveness of CL depends on the scoring function, which quantifies the data points and ranks the dataset.

Existing CL methods rely on two types of scoring functions. Automatic scoring functions derive difficulty from the model itself, typically through training loss, prediction confidence, or a teacher network~\cite{weinshall2018ttcl,jiang2015spl}. While generalizable, they are computationally expensive, requiring either a pre-trained model or per-iteration scoring function values during training, and the resulting difficulty values are specific to a given architecture. Domain-knowledge-based scoring functions, in contrast, are pre-defined from the dataset using expert-crafted heuristics tailored to a particular domain~\cite{gu2021currmg,zhang2022learning}. These avoid model dependence but rely on expert knowledge that does not transfer beyond the dataset they were designed for, limiting their applicability.

A more practical alternative is a generalizable pre-defined scoring function,
computed from the dataset independently of the target architecture. Such
measures have been used in other modalities, including sentence-length-based
difficulty in NLP~\cite{platanios2019} and masked-region-based difficulty in
CV~\cite{jarcua2024cbm}. These examples illustrate difficulty measures that can
be computed prior to model training. To the best of our knowledge, no
analogous generalizable, structure-agnostic scoring function based on node
attributes has been established for graph classification.

Following the uncertainty-as-difficulty principle behind these measures, we
score a graph by the Shannon entropy of its node attribute distribution. As a
function of the node-attribute multiset alone, this score is invariant to the
edge set: graphs with matching attribute distributions score identically
regardless of how their nodes are wired. It therefore isolates feature
complexity from any structural confound, letting us measure how far attribute
complexity alone drives the benefit of curriculum ordering in GNN training.


We term this scoring function Tag Entropy and validate it through a
comprehensive empirical study across multiple datasets, backbones, and
competing curriculum strategies. Our main contributions are summarized as
follows:

\begin{itemize}
    \item We propose Tag Entropy, a novel scoring function based on information theory that quantifies graph complexity in a domain-agnostic and structure-agnostic manner, enabling difficulty estimation for graph classification within the curriculum learning paradigm.
    \item We perform a comprehensive empirical study across multiple benchmark
    datasets, representative GNN architectures, and competing curriculum learning strategies, providing a thorough validation of our approach.
    \item Across four datasets and three GNN backbones, Tag Entropy is competitive with or exceeds twelve baselines and attains the most best-in-setting results (4 of 12) of any method, while requiring no auxiliary networks or per-iteration scoring.
    \item To ensure full reproducibility of our results, the source code and experimental configurations are publicly available\footnote{\href{https://github.com/Brain-Inspired-Intelligence-Lab/graph-tag-entropy}{github.com/Brain-Inspired-Intelligence-Lab/graph-tag-entropy}}.
\end{itemize}

\section{Related Work}
\label{sec:related_work}

\subsection{Graph Neural Networks and Expressive Power}
Graph Neural Networks follow a recursive neighborhood aggregation scheme, where each node updates its representation by aggregating features from its topological neighbors. Foundational architectures such as Graph Convolutional Networks (GCN) \cite{kipf2016gcn} and Graph Attention Networks (GAT) \cite{velickovic2017gat} have achieved widespread adoption. However, it has been theoretically proven that standard message-passing GNNs are at most as powerful as the 1-dimensional Weisfeiler-Lehman (1-WL) graph isomorphism test. To achieve higher discriminative power, the Graph Isomorphism Network (GIN) \cite{xu2018gin} was introduced, which utilizes injective aggregation functions. Despite their theoretical guarantees, the practical optimization of highly expressive models like GIN remains sensitive to the presentation order of training data.

\subsection{Curriculum Learning in Machine Learning}
Curriculum Learning (CL) \cite{bengio2009, wang2021survey} improves model training by organizing the training data in a meaningful, easy-to-hard order. A popular extension is Self-Paced Learning (SPL) \cite{jiang2015spl}, which dynamically defines sample difficulty based on the model's current loss. SuperLoss \cite{castells2020superloss} further refines this by dynamically down-weighting samples with excessively high loss. While effective in standard computer vision domains, these loss-based metrics struggle in graph classification tasks, where the inherent topological diversity of the data causes high loss variance.

\subsection{Curriculum Learning for Graphs}
Applying CL to graph-structured data is an emerging field. The recently proposed CurBench \cite{zhou2023curbench} provides a benchmark for evaluating CL in GNNs, highlighting the lack of universally effective difficulty metrics for graphs. Some existing approaches attempt to define difficulty based on superficial structural heuristics, such as node degree, graph size, or edge density. Alternatively, other methods rely on loss signals during training. However, these approaches often struggle to capture the true informational complexity of the data, leading to unstable training dynamics. To address this gap, our approach introduces a static, proactive difficulty score based on information theory to ensure more stable and deterministic training.

\section{Methodology}
\label{sec:methodology}

We propose a curriculum learning framework that sorts graph samples based on attribute complexity. The framework consists of two primary components: (1) Tag Entropy difficulty scoring and (2) a dynamic root-pacing training schedule.

\subsection{Preliminaries: Curriculum Learning}
\label{sec:preliminaries}

Curriculum Learning (CL) is a training strategy inspired by the human cognitive process, where learning progresses systematically from simple concepts to more complex ones \cite{bengio2009, wang2021survey}. CL uses a complexity/difficulty measure as the \textit{scoring function} to rank all the training samples and then the training process begins with the simpler data. As the model trains, more difficult samples are progressively introduced into the training pool.

\begin{figure}[!b]
    \centering
    \includegraphics[width=\linewidth]{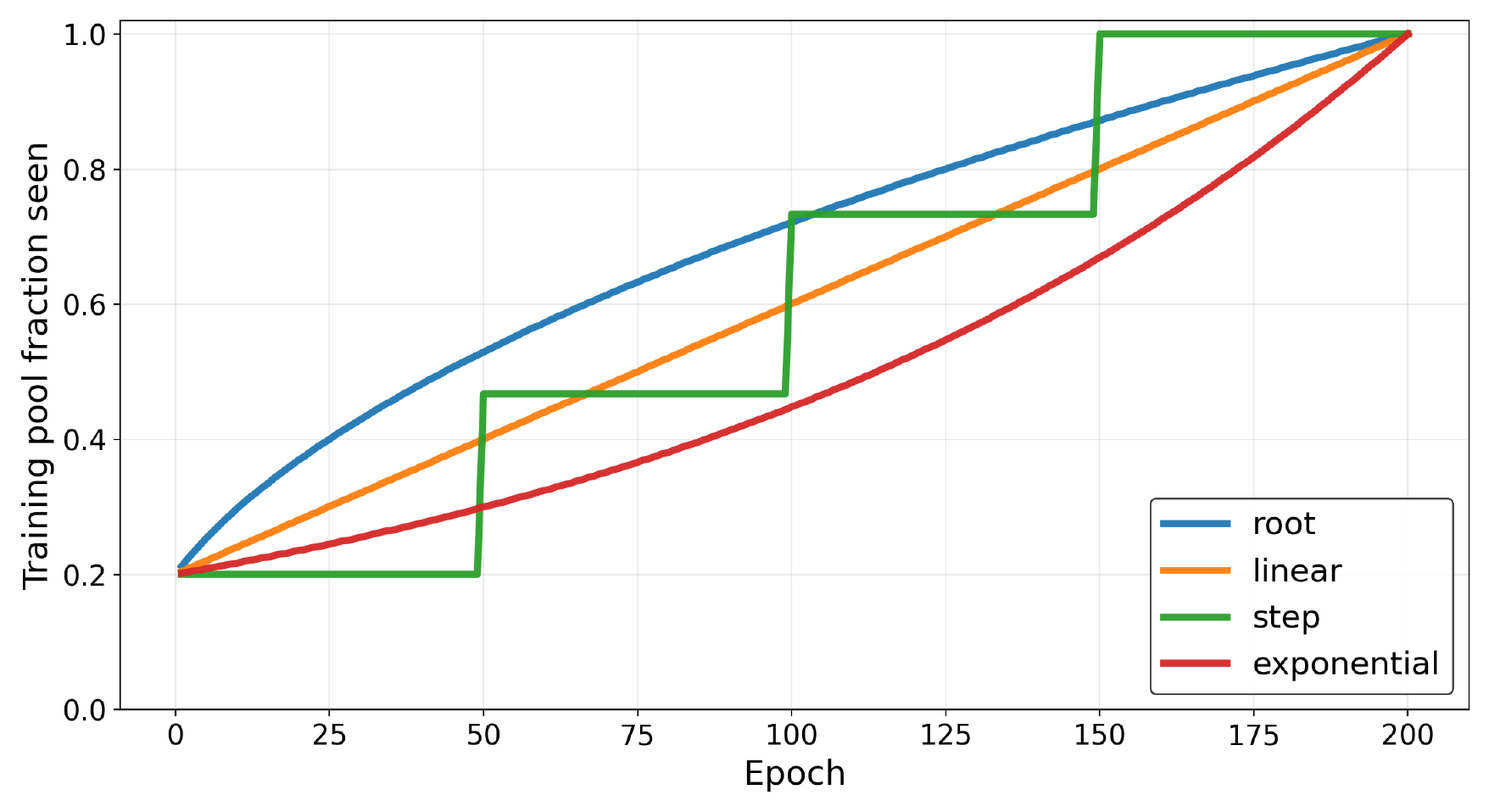} 
    \caption{Visualization of standard pacing functions in CL. Different pacing strategies (Root, Linear, Step, Exponential) dictate the trajectory and rate at which the remaining, more difficult samples are introduced into the training pool over the epochs.}
    \label{fig:cl_pacing_intro}
\end{figure}

The rate at which new, complex data is introduced is governed by a \textit{pacing function}. As illustrated in Fig.~\ref{fig:cl_pacing_intro}, various pacing strategies dictate the trajectory of data exposure over time. Therefore, a successful curriculum framework requires a robust, objective difficulty scorer to rank the samples, and an appropriate pacing schedule to control their introduction.

\subsection{Scoring Function: Tag Entropy}
We hypothesize that graphs with uniformly distributed node tags (high entropy) are theoretically harder for a GNN to process than highly homogeneous ones (low entropy). To quantify this, Tag Entropy measures how evenly node tags are distributed within a specific graph. 

For a graph with $N$ nodes and distinct integer tags $\mathcal{T} = \{t_1, \dots, t_K\}$, the empirical probability of tag $t_i$ is:
\begin{equation}
p_i = \frac{\text{count}(t_i)}{N}
\end{equation}
The graph-level Shannon entropy is computed as:
\begin{equation}
H = -\sum_{i=1}^{K} p_i \log(p_i + \varepsilon)
\end{equation}
where $\varepsilon = 10^{-12}$. To bound the metric across varying tag cardinalities, we normalize this by the maximum possible entropy:
\begin{equation}
H_{\max} = \log(K), \quad \text{for } K > 1
\end{equation} 
The final normalized difficulty score (Tag Entropy) is:
\begin{equation}
H_{norm} = \frac{H}{H_{\max}}
\end{equation}
A low $H_{norm}$ indicates low informational difficulty (repeated tags), while $H_{norm} \approx 1$ indicates high difficulty (balanced, diverse tags). Therefore, we define $H_{norm}$ as the tag-based difficulty score and order the graphs in ascending $H_{norm}$, from easier to harder samples.

\begin{figure*}[!t]
    \centering
    \begin{minipage}{0.48\textwidth}
        \centering
        \includegraphics[width=\linewidth]{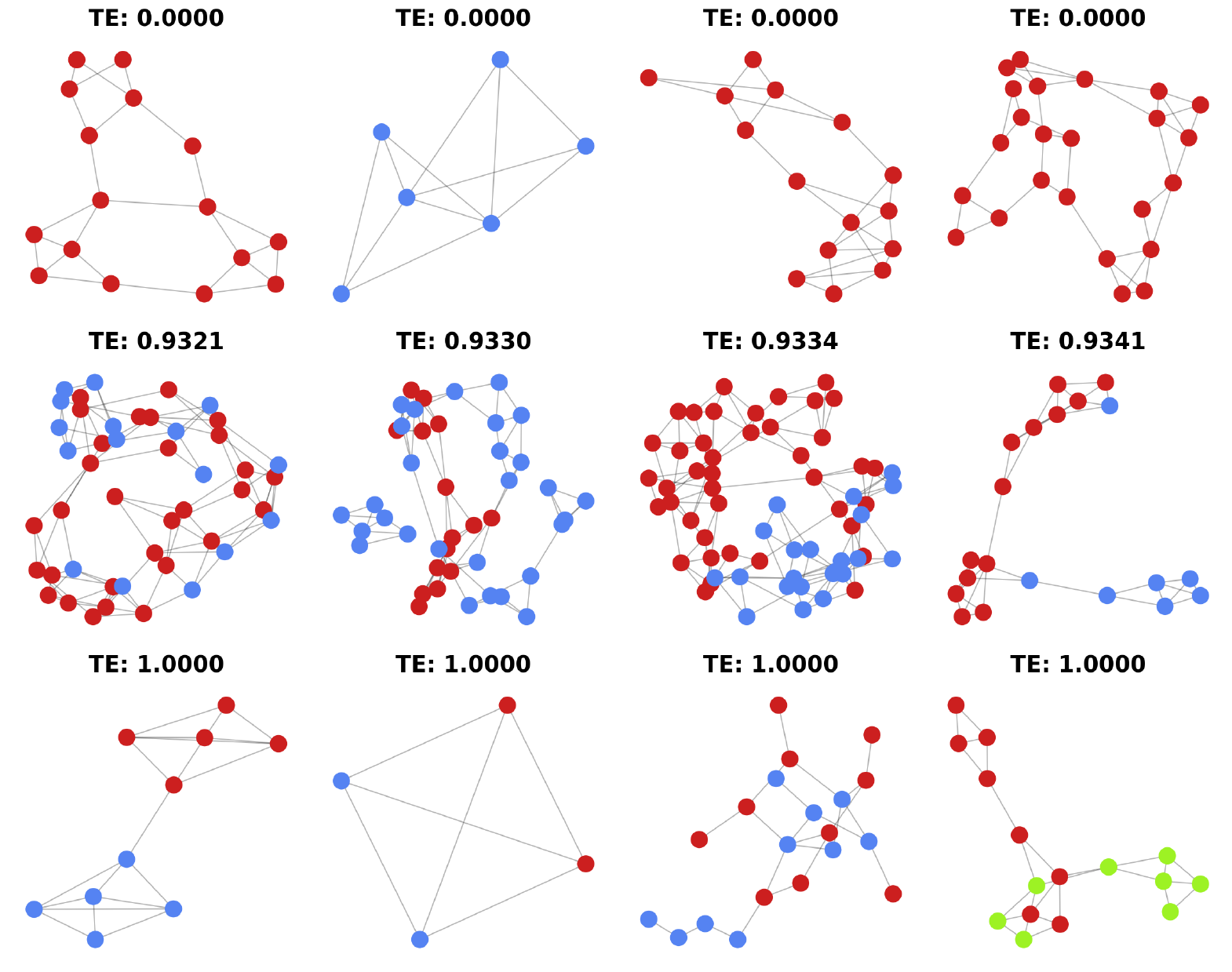}
        \vspace{0.1cm}
        \centerline{\small (a) PROTEINS} 
    \end{minipage}\hfill
    \begin{minipage}{0.48\textwidth}
        \centering
        \includegraphics[width=\linewidth]{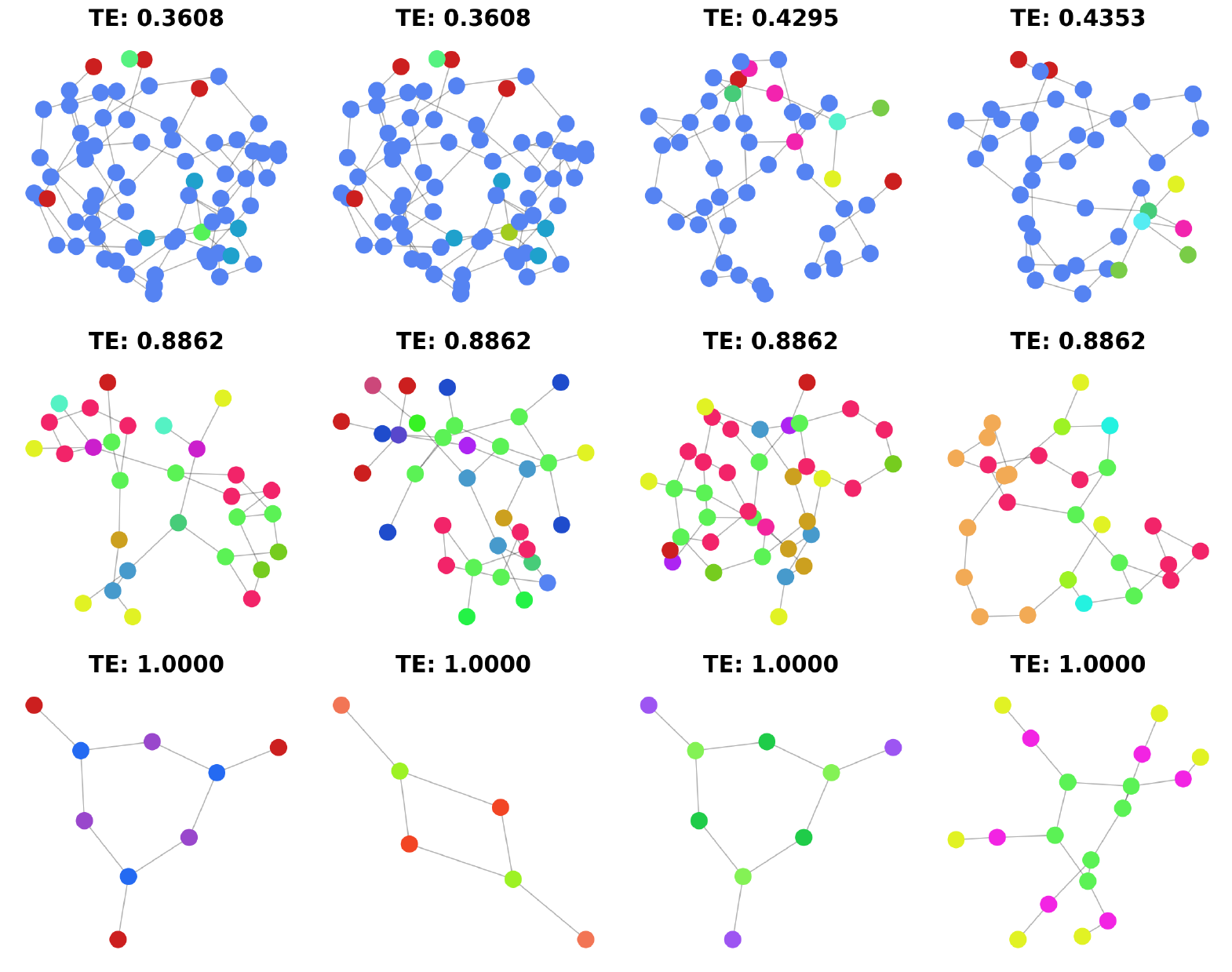}
        \vspace{0.1cm}
        \centerline{\small (b) OGBG-MOLHIV} 
    \end{minipage}
    
   \caption{Tag Entropy (TE) scores across diverse graphs.
   (a) PROTEINS: low-entropy graphs have uniform secondary-structure tags; high-entropy graphs show heterogeneous attribute combinations.
   (b) OGBG-MOLHIV: the 9D-to-discrete mapping represents joint categorical
   atom-feature states, with more diverse joint states producing higher
   Tag Entropy. In both panels, node colors denote distinct tags; best viewed in color.}
    \label{fig:combined_tag_entropy}
\end{figure*}

Representative low- and high-entropy graphs are illustrated in
Fig.~\ref{fig:combined_tag_entropy}.

\subsection{Pacing Function}
To dictate the proportion of data available at training epoch $t$, we employ a root-based pacing schedule. Let $c_0$ be the initial data proportion and $T$ the total curriculum epochs. The competence function is:
\begin{equation}
c(t) = \min\left(1, \sqrt{\frac{t}{T}(1 - c_0^2) + c_0^2}\right)
\end{equation}
This schedule ensures a rapid initial introduction of data complexity that gradually tapers off as the model approaches the full dataset distribution.

\subsection{Unified Tag Representation Across Datasets}

For PROTEINS, MUTAG, and NCI1, each node is represented by a single discrete tag, allowing Tag Entropy to be computed directly from the distribution of integer node labels. In contrast, OGBG-MOLHIV represents each node using a 9-dimensional categorical feature vector. Since each dimension takes values from a predefined discrete set, the number of possible feature combinations is finite. Therefore, we map each unique 9-dimensional feature tuple to a unique integer identifier. This converts OGBG-MOLHIV node features into the same single-tag format used by the other datasets, while preserving the joint categorical state of each node. The standard Tag Entropy calculation is then applied without modifying the entropy formulation.

\section{Experimental Setup}
\label{sec:experiments}

\subsection{Datasets}
\begin{figure}[!t]
    \centering
    \includegraphics[width=\columnwidth]
    {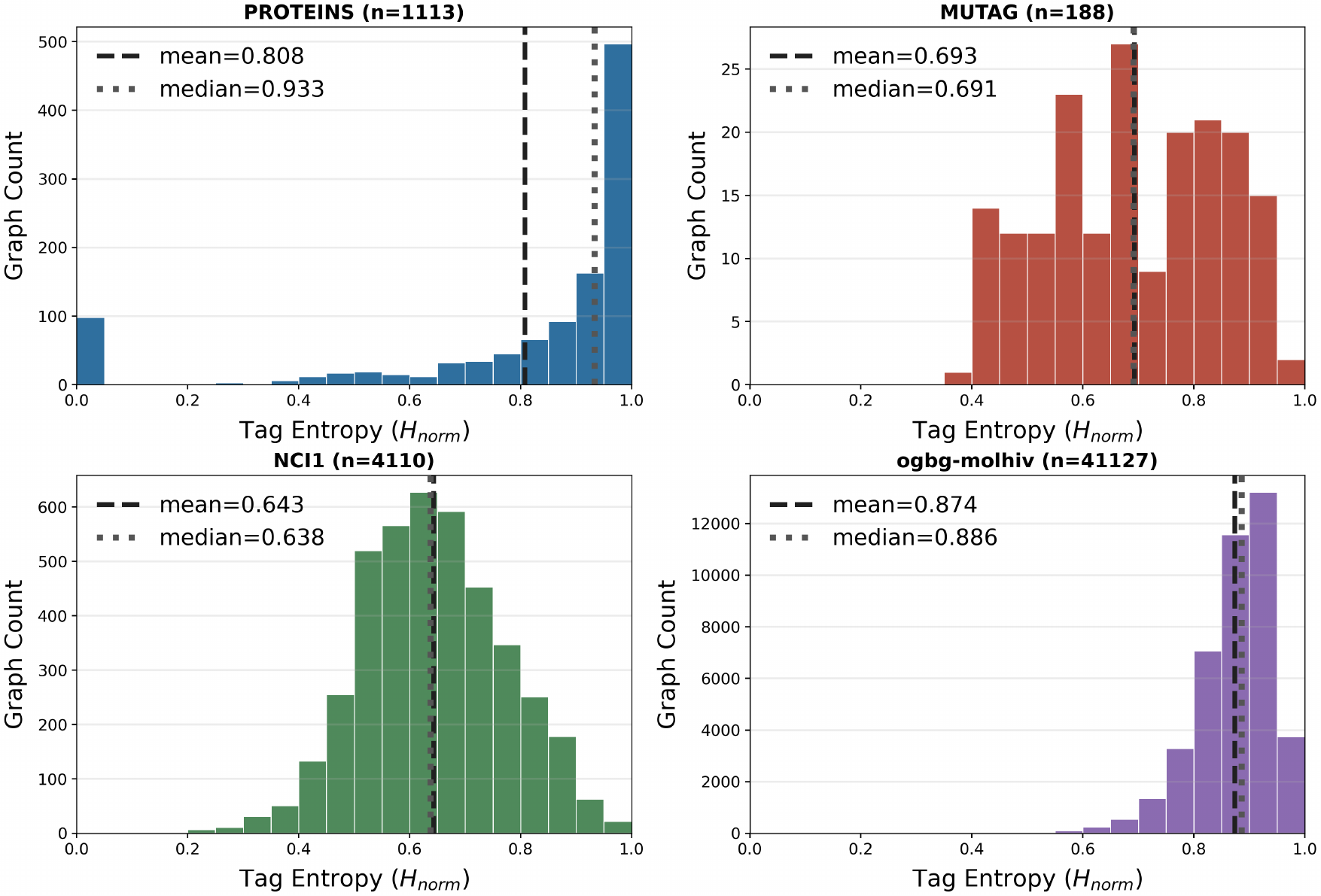}
    \vspace{-3mm}
    \caption{Tag Entropy (TE) distributions across the four datasets.}
    \label{fig:entropy_distributions}
    \vspace{-4mm}
\end{figure}

We evaluate our framework on four benchmarks spanning 3 to 382 unique node tags; their TE distributions (Fig.~\ref{fig:entropy_distributions}) span a wide range, confirming a non-degenerate easy-to-hard ordering.

\begin{itemize}
    \item PROTEINS: 1,113 graphs where node tags (3 unique types) represent secondary structure elements such as helices, sheets, and coils \cite{morris2020tudataset}.
    \item MUTAG: 188 graphs representing chemical compounds for mutagenicity classification. Node tags comprise 7 unique atomic elements, such as Carbon for structural backbones, Oxygen for functional groups, and specific halogens like Chlorine and Fluorine \cite{morris2020tudataset}.
    \item NCI1: 4,110 graphs representing drug-like compounds. Node tags span 37 unique atomic elements to capture a much broader range of the periodic table, including common organic atoms (Carbon, Nitrogen, Oxygen) as well as Sulfur, Phosphorus, and various halogens \cite{morris2020tudataset}.
    \item OGBG-MOLHIV: A large-scale dataset \cite{hu2020ogb} of 41,127 graphs for predicting HIV replication inhibition. It features 382 unique discrete tags compressed from 9D joint atom states (e.g., atomic number, chirality, hybridization).
\end{itemize}

\subsection{Implementation Details}
All models are optimized using Adam. For the PROTEINS, MUTAG, and NCI1 datasets, we employ an initial learning rate of 0.01. The root-pacing schedule \cite{platanios2019} is configured with an initial model competence of $c_0 = 0.2$ and reaches full dataset exposure at target epoch $T = 200$. To ensure consistency and full reproducibility, all experiments are executed across five independent random seeds (42, 666, 777, 888, and 999) following CurBench benchmark \cite{zhou2023curbench}. 

Limited hyperparameter tuning was further conducted to assess the sensitivity of the Tag Entropy to training configurations. The final performance is reported as the mean test accuracy/ROC-AUC alongside the standard deviation.


\section{Results and Discussion}
\label{sec:results}
\subsection{Main Performance Comparison}
Tables~\ref{tab:results_gcn}, \ref{tab:results_gat}, and
\ref{tab:results_gin} present the test metrics across datasets and
architectures. For rigorous and fair evaluation, the performance metrics
of all competitive curriculum baselines are directly sourced from the
established CurBench benchmark. The proposed Tag Entropy curriculum
demonstrates competitive performance, establishing top results across
several dataset-architecture pairings. Notably, on the GAT backbone,
our framework achieves the highest accuracy across MUTAG and NCI1
compared to state-of-the-art baselines, while maintaining competitive
generalization on the larger \texttt{ogbg-molhiv} dataset.

The most significant performance gain is observed using the GIN backbone on the PROTEINS dataset. While the standard GIN baseline achieves 74.11\% accuracy, Tag Entropy curriculum obtains 77.86\%, an absolute improvement of 3.75\%. Additionally, with GIN architecture, Tag Entropy achieves a 74.54\% ROC-AUC on \texttt{ogbg-molhiv}, successfully outperforming half of the baselines and confirming the framework's scalability.

\begin{table}[htbp]
    \centering
    \caption{Performance Comparison (GCN Backbone). Test metrics are Accuracy (\%) for MUTAG, PROTEINS, and NCI1, and ROC-AUC (\%) for ogbg-molhiv. Subscripts denote standard deviation.}
    \label{tab:results_gcn}
    \resizebox{\columnwidth}{!}{%
    \begin{tabular}{lcccc}
        \toprule
        \textbf{Method} & \textbf{MUTAG} & \textbf{PROTEINS} & \textbf{NCI1} & \textbf{ogbg-molhiv} \\
        \midrule
        Non-CL & 73.68$_{2.11}$ & 70.71$_{4.20}$ & 69.59$_{1.23}$ & 75.84$_{1.02}$ \\
        SPL \cite{jiang2015spl} & 71.58$_{7.14}$ & 69.46$_{5.91}$ & 68.42$_{1.90}$ & \textbf{77.41$_{1.15}$} \\
        TTCL \cite{weinshall2018ttcl} & 70.52$_{7.14}$ & 72.68$_{7.63}$ & 70.90$_{2.21}$ & 75.89$_{0.81}$ \\
        MCL \cite{zhou2018mcl} & 71.58$_{7.14}$ & 70.54$_{5.15}$ & 68.56$_{1.04}$ & 74.10$_{1.40}$ \\
        ScreenerNet \cite{kim2018screenernet} & 72.63$_{3.94}$ & 71.96$_{5.61}$ & 69.78$_{2.22}$ & 73.71$_{0.45}$ \\
        LRE \cite{ren2018lre} & 70.52$_{9.18}$ & 68.03$_{6.17}$ & 58.23$_{1.60}$ & 73.74$_{1.48}$ \\
        MW-Net \cite{shu2019mwnet} & 74.73$_{2.11}$ & 70.54$_{4.55}$ & 68.71$_{1.78}$ & 75.57$_{1.03}$ \\
        DCL \cite{saxena2019dcl} & 74.73$_{2.11}$ & 71.96$_{3.46}$ & 70.51$_{0.66}$ & 75.78$_{1.39}$ \\
        DDS \cite{wang2020dds} & \textbf{74.74$_{3.94}$} & \textbf{73.21$_{4.41}$} & 71.39$_{1.29}$ & 70.48$_{3.02}$ \\
        DIHCL \cite{zhou2020dihcl} & 71.58$_{5.37}$ & 73.03$_{3.59}$ & 67.40$_{1.71}$ & 70.47$_{2.10}$ \\
        SuperLoss \cite{castells2020superloss} & 71.58$_{5.37}$ & 72.32$_{3.44}$ & 70.22$_{2.00}$ & 75.97$_{1.03}$ \\
        Adaptive CL \cite{kong2021adaptivecl} & 73.68$_{3.33}$ & 72.68$_{4.84}$ & 69.88$_{2.17}$ & 75.49$_{1.13}$ \\
        \midrule
        \textbf{Tag Entropy} & 72.63$_{6.14}$ & 71.43$_{2.75}$ & \textbf{71.49$_{2.84}$} & 75.86$_{1.16}$ \\
        \bottomrule
    \end{tabular}%
    }
\end{table}

\begin{table}[htbp]
    \centering
    \caption{Performance Comparison (GAT Backbone). Test metrics are Accuracy (\%) for MUTAG, PROTEINS, and NCI1, and ROC-AUC (\%) for ogbg-molhiv. Subscripts denote standard deviation.}
    \label{tab:results_gat}
    \resizebox{\columnwidth}{!}{%
    \begin{tabular}{lcccc}
        \toprule
        \textbf{Method} & \textbf{MUTAG} & \textbf{PROTEINS} & \textbf{NCI1} & \textbf{ogbg-molhiv} \\
        \midrule
        Non-CL & 69.47$_{6.14}$ & 64.46$_{2.96}$ & 56.74$_{2.86}$ & 68.07$_{2.34}$ \\
        SPL \cite{jiang2015spl} & 64.21$_{11.72}$ & 69.29$_{6.93}$ & 56.49$_{2.61}$ & 69.69$_{2.38}$ \\
        TTCL \cite{weinshall2018ttcl} & 69.47$_{6.98}$ & \textbf{69.82$_{7.13}$} & 56.79$_{1.40}$ & 68.27$_{2.04}$ \\
        MCL \cite{zhou2018mcl} & 64.21$_{11.24}$ & 69.64$_{6.29}$ & 57.56$_{2.63}$ & 69.25$_{3.06}$ \\
        ScreenerNet \cite{kim2018screenernet} & 64.21$_{8.42}$ & 65.71$_{5.25}$ & 54.55$_{2.64}$ & 71.13$_{2.07}$ \\
        LRE \cite{ren2018lre} & 66.31$_{11.34}$ & 66.43$_{1.84}$ & 54.11$_{2.32}$ & 66.59$_{2.45}$ \\
        MW-Net \cite{shu2019mwnet} & 61.84$_{9.40}$ & 66.78$_{3.01}$ & 57.56$_{2.29}$ & 68.54$_{3.76}$ \\
        DCL \cite{saxena2019dcl} & 67.37$_{14.28}$ & 68.03$_{7.39}$ & 59.37$_{1.59}$ & \textbf{72.64$_{1.16}$} \\
        DDS \cite{wang2020dds} & 66.31$_{7.14}$ & 67.14$_{3.31}$ & 53.24$_{1.81}$ & 68.50$_{2.05}$ \\
        DIHCL \cite{zhou2020dihcl} & 72.63$_{8.42}$ & 65.00$_{6.81}$ & 57.18$_{1.73}$ & 69.07$_{2.79}$ \\
        SuperLoss \cite{castells2020superloss} & 67.37$_{13.06}$ & 63.93$_{2.63}$ & 57.08$_{2.27}$ & 70.58$_{1.52}$ \\
        Adaptive CL \cite{kong2021adaptivecl} & 67.37$_{10.21}$ & 68.39$_{3.07}$ & 57.61$_{2.22}$ & 69.71$_{1.84}$ \\
        \midrule
        \textbf{Tag Entropy} & \textbf{73.68$_{6.45}$} & 66.43$_{5.42}$ & \textbf{59.51$_{2.49}$} & 69.10$_{2.82}$ \\
        \bottomrule
    \end{tabular}%
    }
\end{table}

\begin{table}[htbp]
    \centering
    \caption{Performance Comparison (GIN Backbone). Test metrics are Accuracy (\%) for MUTAG, PROTEINS, and NCI1, and ROC-AUC (\%) for ogbg-molhiv. Subscripts denote standard deviation.}
    \label{tab:results_gin}
    \resizebox{\columnwidth}{!}{%
    \begin{tabular}{lcccc}
        \toprule
        \textbf{Method} & \textbf{MUTAG} & \textbf{PROTEINS} & \textbf{NCI1} & \textbf{ogbg-molhiv} \\
        \midrule
        Non-CL & 86.84$_{7.90}$ & 74.11$_{4.24}$ & 79.32$_{1.40}$ & 74.72$_{1.36}$ \\
        SPL \cite{jiang2015spl} & 82.10$_{5.37}$ & 72.86$_{5.13}$ & 77.54$_{1.69}$ & \textbf{76.53$_{1.97}$} \\
        TTCL \cite{weinshall2018ttcl} & 84.21$_{7.44}$ & 75.71$_{2.36}$ & 80.24$_{1.67}$ & 75.13$_{1.55}$ \\
        MCL \cite{zhou2018mcl} & 84.21$_{6.45}$ & 75.72$_{3.93}$ & 75.67$_{1.00}$ & 74.20$_{0.48}$ \\
        ScreenerNet \cite{kim2018screenernet} & 82.10$_{7.14}$ & 75.71$_{1.82}$ & 79.61$_{1.09}$ & 74.39$_{1.24}$ \\
        LRE \cite{ren2018lre} & 78.95$_{3.72}$ & 72.68$_{5.46}$ & 71.41$_{1.71}$ & 73.49$_{2.36}$ \\
        MW-Net \cite{shu2019mwnet} & \textbf{88.42$_{2.10}$} & 73.75$_{4.10}$ & 79.22$_{1.21}$ & 75.22$_{0.80}$ \\
        DCL \cite{saxena2019dcl} & 85.26$_{8.42}$ & 74.11$_{3.14}$ & 79.66$_{1.39}$ & 75.23$_{2.22}$ \\
        DDS \cite{wang2020dds} & 85.26$_{3.94}$ & 70.31$_{2.78}$ & 77.62$_{3.58}$ & 72.85$_{2.67}$ \\
        DIHCL \cite{zhou2020dihcl} & 85.53$_{4.36}$ & 73.75$_{4.54}$ & 76.55$_{1.70}$ & 72.43$_{1.80}$ \\
        SuperLoss \cite{castells2020superloss} & 88.42$_{5.16}$ & 77.14$_{4.88}$ & \textbf{82.04$_{1.90}$} & 74.51$_{1.47}$ \\
        Adaptive CL \cite{kong2021adaptivecl} & 86.31$_{4.21}$ & 75.89$_{3.79}$ & 79.32$_{1.90}$ & 76.17$_{1.46}$ \\
        \midrule
        \textbf{Tag Entropy} & 84.21$_{12.90}$ & \textbf{77.86$_{2.63}$} & 78.44$_{2.46}$ & 74.54$_{1.66}$ \\
        \bottomrule
    \end{tabular}%
    }
\end{table}

Beyond these results, the aggregate behaviour across all twelve
dataset-architecture pairings favours the proposed approach. Tag Entropy
attains the best score in 4 of the 12 settings, twice as many as the
next-strongest baselines (DDS and SPL) which achieve two each. A Friedman
test over the twelve settings confirms that the differences among methods are
statistically significant ($\chi^2 = 39.1$, $p < 10^{-4}$). More importantly,
Tag Entropy is the only method that combines frequent wins with uniformly
reliable behaviour: among all methods winning two or more settings, it is the
only one that never falls into the three lowest scores of any column, whereas
DDS and SPL do so in 4 and 5 settings respectively, yielding a
substantially better mean rank ($5.17$ versus $7.83$ and $8.00$). These top
results are distributed across all three backbones, whereas DDS wins only under GCN and SPL only on ogbg-molhiv, indicating that the gains reflect the intended backbone-agnostic nature of a precomputed difficulty score rather than a single favourable pairing. This reliability is obtained without the auxiliary networks or per-step loss tracking required by reweighting baselines such as DDS, MW-Net, and SuperLoss, and it improves upon Non-CL baseline in 8 of the 12 settings. The advantage is most consistent on NCI1, where Tag Entropy ranks first under two of the three backbones. From the obtained results, the main limitation of the proposed Tag Entropy method is that it does not achieve the top performance on the ogbg-molhiv dataset under any backbone.



\subsection{Ablation Results on Pacing Functions}
\label{sec:ablation_duration}




We evaluate pacing dynamics on PROTEINS using the GIN backbone over five random seeds. First, we compare the candidate pacing functions illustrated in Fig.~\ref{fig:cl_pacing_intro}, with the best observed performance for each function reported in Table~\ref{tab:pacing_functions}. Root pacing achieves the highest accuracy among the Linear, Step, Exponential, and Root schedules.


For the Root pacing scheduler, we further analyze the effects of the initial subset size $(c_0)$ and curriculum duration $(T)$. Table~\ref{tab:ablation_pacing} summarizes the coupled and isolated ablations. The best performance is obtained with $c_0=0.20$ and $T=200$, achieving 77.86\% accuracy.

\begin{table}[htbp]
    \centering
    \caption{Ablation on Root-Pacing Scheduler (GIN on PROTEINS, averaged over 5 seeds). The middle and bottom sections isolate the individual effects of the curriculum duration and the initial subset size, respectively.}
    \label{tab:ablation_pacing}
    \setlength{\tabcolsep}{5pt}
    \begin{tabular}{c l l l}
        \toprule
        \shortstack[l]{~\\\textbf{Configuration}} & \shortstack[l]{\textbf{Initial}\\\textbf{Subset ($c_0$)}} & \shortstack[l]{\textbf{Curriculum}\\\textbf{Epochs ($T$)}} & \shortstack[l]{\textbf{Accuracy}\\\textbf{(\%)}} \\
        \midrule
        \multirow{5}{*}{\shortstack[l]{Coupled\\Pacing}}
            & 10\% & 120 & 75.36$_{1.74}$ \\
            & 15\% & 160 & 74.82$_{4.30}$ \\
            & 20\% & 200 & \textbf{77.86$_{2.63}$} \\
            & 25\% & 240 & 75.72$_{4.52}$ \\
            & 30\% & 280 & 76.79$_{3.73}$ \\
        \midrule
        \multirow{5}{*}{\shortstack[l]{Varying $T$\\Fixed $c_0$}}
            & 20\% & 80  & 77.32$_{3.87}$ \\
            & 20\% & 120 & 76.61$_{2.71}$ \\
            & 20\% & 160 & 75.71$_{3.59}$ \\
            & 20\% & 180 & 74.11$_{3.79}$ \\
            & 20\% & 200 & \textbf{77.86$_{2.63}$} \\
        \midrule
        \multirow{5}{*}{\shortstack[l]{Varying $c_0$\\Fixed $T$}}
            & 10\% & 200 & 75.36$_{3.31}$ \\
            & 15\% & 200 & 76.78$_{5.75}$ \\
            & 20\% & 200 & \textbf{77.86$_{2.63}$} \\
            & 25\% & 200 & 76.43$_{4.40}$ \\
            & 30\% & 200 & 73.39$_{2.31}$ \\
        \bottomrule
    \end{tabular}
\end{table}

\begin{table}[htbp]
    \centering
    \caption{Ablation of Curriculum Pacing Functions on the PROTEINS Dataset (GIN Backbone).}
    \label{tab:pacing_functions}
    \begin{tabular}{lcc}
        \toprule
        \textbf{Pacing Type} &
        \shortstack[c]{\textbf{Mean Accuracy}\\\textbf{(\%)}} &
        \shortstack[c]{\textbf{Standard Deviation}\\\textbf{(\%)}}  \\
        \midrule
        Linear      & 75.00 & 4.42 \\
        Step        & 74.82 & 2.31 \\
        Exponential & 73.39 & 6.04 \\
        Root & \textbf{77.86} & \textbf{2.63} \\
        \bottomrule
    \end{tabular}
\end{table}

\subsection{Hyperparameter Sensitivity and Tuning}

\begin{figure}[!t]
    \centering
    \includegraphics[width=\columnwidth]{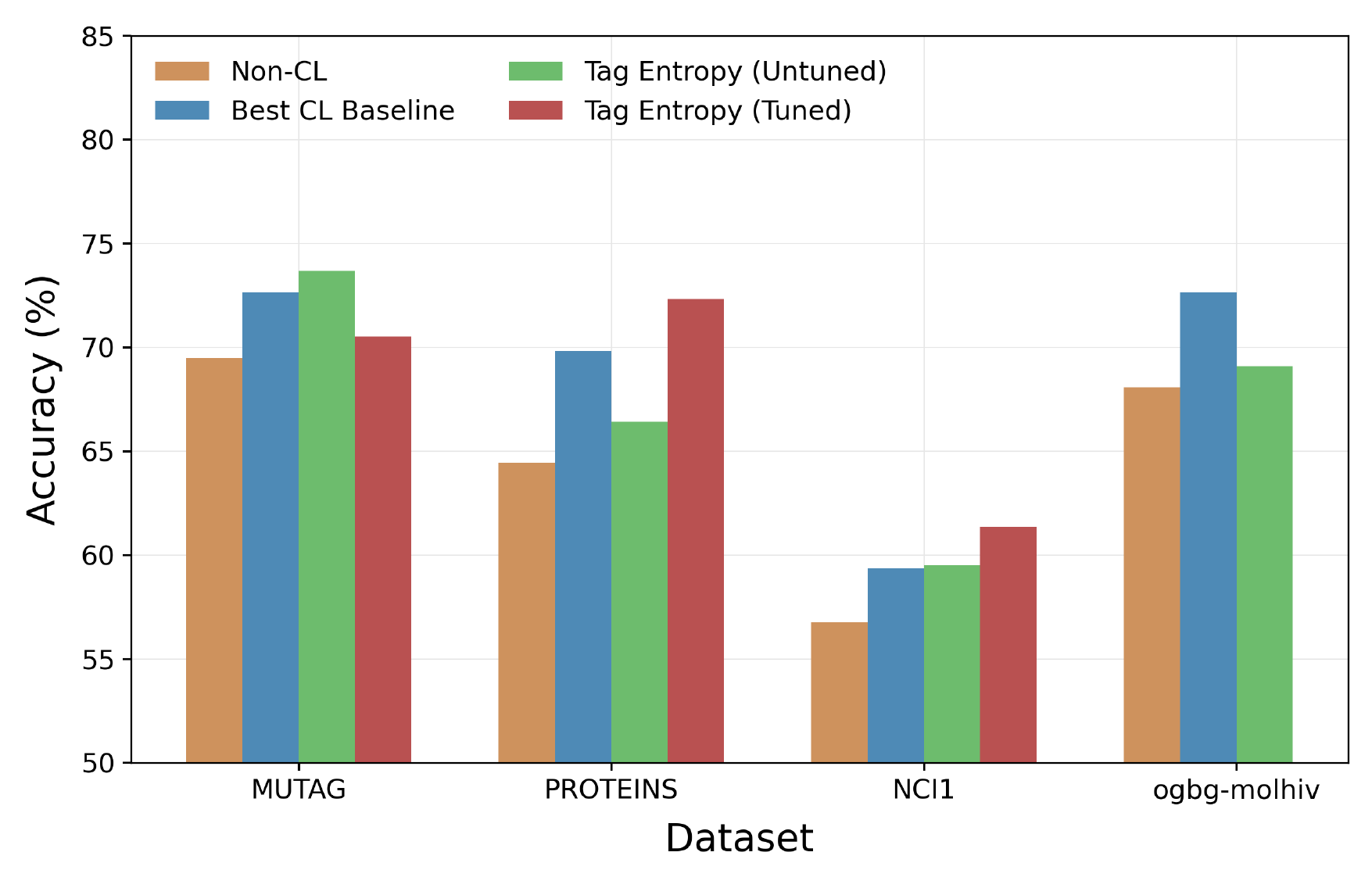}
    \vspace{-3mm}
    \caption{Visualized performance comparison of the GAT backbone across
    different graph datasets. Note that the y-axis is restricted to the
    range 50\%--85\%. Hyperparameter tuning was not performed on the
    ogbg-molhiv dataset.}
    \label{fig:gat_accuracy_plot}
    \vspace{-4mm}
\end{figure}

Hyperparameter tuning improved the GAT backbone to 72.32\% on PROTEINS and 61.36\% on NCI1 (Fig.~\ref{fig:gat_accuracy_plot}), but did not surpass the untuned 73.68\% result on MUTAG. For GCN, tuned performance reached 74.73\% on MUTAG and 71.96\% on PROTEINS. For GIN, tuning mainly helped MUTAG: accuracy rose to 85.26\% and the untuned variance ($\pm$12.90) fell to $\pm$4.40, showing the instability was a tuning artifact.

\section{Conclusion and Future Work}
\label{sec:conclusion}

This paper introduces a novel, information-aware curriculum learning framework for graph classification using Graph Neural Networks. By identifying that uniform sampling ignores the informational variance inherent in graph data, we proposed a  difficulty metric that leverages uncertainty in the dataset using the novel Tag Entropy score. 
Extensive experiments confirm that our framework achieves substantial performance gains, specifically elevating GIN accuracy on PROTEINS to 77.86\% and ranking first under GAT on MUTAG and NCI1. Future work will extend Tag Entropy to continuous feature vector based datasets as well as explore the integration of this feature information based approach with structural information based approaches with experimental evaluations spanning beyond the graph classification tasks.

\section*{Acknowledgment}
This work was supported by a research grant from the Sri Lanka Institute of
Information Technology, Sri Lanka (Grant No.\ PVC(R\&I)/RG/2025/12). The
authors thank Mr.\ Chanuka Karavita for insightful discussions and valuable
feedback that helped improve this work.

\bibliographystyle{IEEEtran}
\bibliography{references}

@inproceedings{bengio2009,
  title={Curriculum Learning},
  author={Bengio, Yoshua and Louradour, J{\'e}r{\^o}me and Collobert, Ronan and Weston, Jason},
  booktitle={Proceedings of the 26th Annual International Conference on Machine Learning},
  pages={41--48},
  year={2009},
  publisher={ACM},
  doi={10.1145/1553374.1553380}
}

@inproceedings{kipf2016gcn,
  title={Semi-Supervised Classification with Graph Convolutional Networks},
  author={Kipf, Thomas N. and Welling, Max},
  booktitle={International Conference on Learning Representations},
  year={2017}
}

@inproceedings{velickovic2017gat,
  title={Graph Attention Networks},
  author={Veli{\v{c}}kovi{\'c}, Petar and Cucurull, Guillem and Casanova, Arantxa and Romero, Adriana and Li{\`o}, Pietro and Bengio, Yoshua},
  booktitle={International Conference on Learning Representations},
  year={2018}
}

@inproceedings{xu2018gin,
  title={How Powerful are Graph Neural Networks?},
  author={Xu, Keyulu and Hu, Weihua and Leskovec, Jure and Jegelka, Stefanie},
  booktitle={International Conference on Learning Representations},
  year={2019}
}

@inproceedings{jiang2015spl,
  title={Self-Paced Curriculum Learning},
  author={Jiang, Lu and Meng, Deyu and Zhao, Qian and Shan, Shiguang and Hauptmann, Alexander},
  booktitle={Proceedings of the AAAI Conference on Artificial Intelligence},
  volume={29},
  number={1},
  pages={2694--2701},
  year={2015},
  doi={10.1609/aaai.v29i1.9608}
}

@inproceedings{platanios2019,
  title={Competence-Based Curriculum Learning for Neural Machine Translation},
  author={Platanios, Emmanouil Antonios and Stretcu, Otilia and Neubig, Graham and P{\'o}czos, Barnab{\'a}s and Mitchell, Tom},
  booktitle={Proceedings of the 2019 Conference of the North American Chapter of the Association for Computational Linguistics: Human Language Technologies, Volume 1 (Long and Short Papers)},
  pages={1162--1172},
  year={2019},
  publisher={Association for Computational Linguistics},
  doi={10.18653/v1/N19-1119}
}

@inproceedings{castells2020superloss,
  title={{SuperLoss}: A Generic Loss for Robust Curriculum Learning},
  author={Castells, Thibault and Weinzaepfel, Philippe and Revaud, Jerome},
  booktitle={Advances in Neural Information Processing Systems},
  volume={33},
  pages={4308--4319},
  year={2020}
}

@article{wang2021survey,
  title={A Survey on Curriculum Learning},
  author={Wang, Xin and Chen, Yudong and Zhu, Wenwu},
  journal={IEEE Transactions on Pattern Analysis and Machine Intelligence},
  volume={44},
  number={9},
  pages={4555--4576},
  year={2022},
  doi={10.1109/TPAMI.2021.3069908}
}

@inproceedings{zhou2023curbench,
  title={{CurBench}: Curriculum Learning Benchmark},
  author={Zhou, Yuwei and others},
  booktitle={Proceedings of the 41st International Conference on Machine Learning},
  volume={235},
  series={Proceedings of Machine Learning Research},
  pages={62088--62107},
  year={2024},
  publisher={PMLR}
}

@inproceedings{hu2020ogb,
  title={{Open Graph Benchmark}: Datasets for Machine Learning on Graphs},
  author={Hu, Weihua and others},
  booktitle={Advances in Neural Information Processing Systems},
  volume={33},
  pages={22118--22133},
  year={2020}
}

@inproceedings{weinshall2018ttcl,
  title={Curriculum Learning by Transfer Learning: Theory and Experiments with Deep Networks},
  author={Weinshall, Daphna and Cohen, Gad and Amir, Dan},
  booktitle={Proceedings of the 35th International Conference on Machine Learning},
  volume={80},
  series={Proceedings of Machine Learning Research},
  pages={5238--5246},
  year={2018},
  publisher={PMLR}
}

@inproceedings{zhou2018mcl,
  title={Minimax Curriculum Learning: Machine Teaching with Desirable Difficulties and Scheduled Diversity},
  author={Zhou, Tianyi and Bilmes, Jeff},
  booktitle={International Conference on Learning Representations},
  year={2018}
}

@article{kim2018screenernet,
  title={{ScreenerNet}: Learning Self-Paced Curriculum for Deep Neural Networks},
  author={Kim, Tae-Hoon and Choi, Jonghyun},
  journal={arXiv:1801.00904},
  year={2018}
}

@inproceedings{ren2018lre,
  title={Learning to Reweight Examples for Robust Deep Learning},
  author={Ren, Mengye and Zeng, Wenyuan and Yang, Bin and Urtasun, Raquel},
  booktitle={Proceedings of the 35th International Conference on Machine Learning},
  volume={80},
  series={Proceedings of Machine Learning Research},
  pages={4334--4343},
  year={2018},
  publisher={PMLR}
}

@inproceedings{shu2019mwnet,
  title={{Meta-Weight-Net}: Learning an Explicit Mapping for Sample Weighting},
  author={Shu, Jun and Xie, Qi and Yi, Lixuan and Zhao, Qian and Zhou, Sanping and Xu, Zongben and Meng, Deyu},
  booktitle={Advances in Neural Information Processing Systems},
  volume={32},
  pages={1919--1930},
  year={2019}
}

@inproceedings{saxena2019dcl,
  title={Data Parameters: A New Family of Parameters for Learning a Differentiable Curriculum},
  author={Saxena, Shreyas and Tuzel, Oncel and DeCoste, Dennis},
  booktitle={Advances in Neural Information Processing Systems},
  volume={32},
  pages={11093--11103},
  year={2019}
}

@inproceedings{wang2020dds,
  title={Optimizing Data Usage via Differentiable Rewards},
  author={Wang, Xinyi and Pham, Hieu and Michel, Paul and Anastasopoulos, Antonios and Carbonell, Jaime and Neubig, Graham},
  booktitle={Proceedings of the 37th International Conference on Machine Learning},
  volume={119},
  series={Proceedings of Machine Learning Research},
  pages={9983--9995},
  year={2020},
  publisher={PMLR}
}

@inproceedings{zhou2020dihcl,
  title={Curriculum Learning by Dynamic Instance Hardness},
  author={Zhou, Tianyi and Wang, Shengjie and Bilmes, Jeffrey},
  booktitle={Advances in Neural Information Processing Systems},
  volume={33},
  pages={8602--8613},
  year={2020}
}

@inproceedings{kong2021adaptivecl,
  title={Adaptive Curriculum Learning},
  author={Kong, Yajing and Liu, Liu and Wang, Jun and Tao, Dacheng},
  booktitle={Proceedings of the IEEE/CVF International Conference on Computer Vision},
  pages={5067--5076},
  year={2021}
}

@inproceedings{gilmer2017neural,
  title={Neural Message Passing for Quantum Chemistry},
  author={Gilmer, Justin and Schoenholz, Samuel S. and Riley, Patrick F. and Vinyals, Oriol and Dahl, George E.},
  booktitle={Proceedings of the 34th International Conference on Machine Learning},
  volume={70},
  series={Proceedings of Machine Learning Research},
  pages={1263--1272},
  year={2017},
  publisher={PMLR}
}

@inproceedings{zhang2018link,
  title={Link Prediction Based on Graph Neural Networks},
  author={Zhang, Muhan and Chen, Yixin},
  booktitle={Advances in Neural Information Processing Systems},
  volume={31},
  pages={5165--5175},
  year={2018}
}

@inproceedings{yan2018spatial,
  title={Spatial Temporal Graph Convolutional Networks for Skeleton-Based Action Recognition},
  author={Yan, Sijie and Xiong, Yuanjun and Lin, Dahua},
  booktitle={Proceedings of the AAAI Conference on Artificial Intelligence},
  volume={32},
  number={1},
  pages={7444--7452},
  year={2018},
  doi={10.1609/aaai.v32i1.12328}
}

@inproceedings{gu2021currmg,
  title={{CurrMG}: A Curriculum Learning Approach for Graph Based Molecular Property Prediction},
  author={Gu, Yaowen and Zheng, Si and Li, Jiao},
  booktitle={2021 IEEE International Conference on Bioinformatics and Biomedicine (BIBM)},
  pages={2686--2693},
  year={2021},
  doi={10.1109/BIBM52615.2021.9669478}
}

@inproceedings{jarcua2024cbm,
  title={{CBM}: Curriculum by Masking},
  author={Jarc{\u{a}}, Andrei and Croitoru, Florinel-Alin and Ionescu, Radu Tudor},
  booktitle={Proceedings of the 27th European Conference on Artificial Intelligence (ECAI 2024)},
  pages={314--321},
  year={2024},
  doi={10.3233/FAIA240503}
}

@inproceedings{zhang2022learning,
  title={Learning to Solve Travelling Salesman Problem with Hardness-Adaptive Curriculum},
  author={Zhang, Zeyang and Zhang, Ziwei and Wang, Xin and Zhu, Wenwu},
  booktitle={Proceedings of the AAAI Conference on Artificial Intelligence},
  volume={36},
  number={8},
  pages={9136--9144},
  year={2022},
  doi={10.1609/aaai.v36i8.20899}
}

@article{morris2020tudataset,
  author  = {C. Morris and N. M. Kriege and F. Bause and K. Kersting and P. Mutzel and M. Neumann},
  title   = {{TUDataset}: A collection of benchmark datasets for learning with graphs},
  journal = {arXiv:2007.08663},
  year    = {2020}
}
\end{document}